%% file: main.tex
\documentclass[10pt,twocolumn,letterpaper]{article}

\usepackage[margin=0.85in]{geometry}
\usepackage[T1]{fontenc}
\usepackage{lmodern}
\usepackage{authblk}

\usepackage[numbers,sort&compress]{natbib}
\makeatletter
\providecommand{\@LN@col}[1]{}
\providecommand{\@LN}[2]{}
\makeatother
\input{preamble}

\usepackage{tikz}
\usetikzlibrary{arrows.meta,positioning,fit,calc,shapes.geometric}
\providecommand{\etal}{\textit{et al.}}
\providecommand{\eg}{e.g.\@}

\providecommand{\cf}{cf.\@}

\definecolor{preprintblue}{rgb}{0.16,0.36,0.60}
\usepackage[breaklinks,colorlinks,allcolors=preprintblue]{hyperref}

\title{Domain-Knowledge-Guided Hybrid Framework for Children's Gait Visual Analysis}

\author[1]{Yu Sun}
\author[2]{Zixuan Wang}
\affil[1]{University of Pennsylvania}
\affil[2]{University of California, San Diego}
\date{}

\begin{document}
\maketitle
\input{sec/0_abstract}
\input{sec/1_intro}
\input{sec/2_related}
\input{sec/3_method}
\input{sec/4_experiments}
\input{sec/5_conclusion}
{
    \small
    \bibliographystyle{plainnat}
    \bibliography{main}
}

\end{document}

%% file: preamble.tex
\usepackage{amsmath}
\usepackage{amssymb}
\usepackage{booktabs}
\usepackage{multirow}
\usepackage{graphicx}
\usepackage{xcolor}
\usepackage{subcaption}
\usepackage{enumitem}
\usepackage{microtype}

\DeclareMathOperator*{\argmax}{arg\,max}

%% file: sec/0_abstract.tex
\begin{abstract}
This report presents our solution to the CVPR 2026 AI for Children Challenge (CV4CHL), which focuses on children's gait visual analysis from 2D keypoint sequences. The challenge comprises two tracks: Edinburgh Visual Gait Score (EVGS) prediction (Track~1) and gait pattern classification of Bilateral Spastic Cerebral Palsy (Track~2). We propose a domain-knowledge-guided hybrid framework that bridges clinical biomechanical expertise with data-driven machine learning. Our approach features five key components: (1)~a hierarchical data cleaning pipeline with double-pass temporal smoothing and per-joint outlier detection to handle inherently noisy pediatric keypoint data; (2)~clinically-informed feature engineering that maps keypoint sequences to biomechanically meaningful joint angles; (3)~a hybrid prediction strategy that fuses machine learning with rule-based clinical heuristics at the decision layer; (4)~cross-track knowledge transfer that leverages EVGS predictions as discriminative features for gait classification; and (5)~a cross-version ensemble mechanism that exploits prediction diversity from heterogeneous feature engineering pipelines. Through systematic experimentation across 14 solution versions, we derive 12 empirical laws governing small-sample clinical machine learning, revealing that data cleaning quality and domain knowledge integration are the primary drivers of generalization, while cross-validation and competition feedback can rank model variants differently under possible distribution shift. Our best recorded competition submission received a combined feedback score of 0.6664 under the then-used evaluation protocol; we distinguish this from the organizers' later standardized re-evaluation.
\end{abstract}

%% file: sec/1_intro.tex
\section{Introduction}
\label{sec:intro}

Gait analysis plays a crucial role in the diagnosis and management of neurodevelopmental disorders in children, particularly Cerebral Palsy (CP)~\cite{gage2009treatment}. The Edinburgh Visual Gait Score (EVGS)~\cite{read2003edinburgh} is a widely adopted clinical tool that enables systematic assessment of gait deviations through observational scoring of 17 biomechanical items per limb. However, EVGS scoring requires trained clinicians and is inherently subjective, motivating the development of automated computational approaches. Similarly, classifying gait patterns in children with Bilateral Spastic CP---such as True Equinus, Jump Gait, Apparent Equinus, and Crouch Gait~\cite{winters1987gait, rodda2004classification}---remains challenging due to subtle inter-class differences and the rarity of certain patterns.

The CVPR 2026 AI for Children Challenge (CV4CHL)~\cite{cv4chl2026} introduces the Children Gait Pose Sequence (CGPS) dataset, comprising 2D keypoint annotations across 339,236 frames from 110 pediatric patients captured in multi-view clinical settings. The challenge features two tracks: Track~1 requires predicting 17 binary EVGS items per limb, while Track~2 involves classifying five gait patterns for patients with Bilateral Spastic CP. The initial competition description assigned equal weights to both tracks, while the organizers later used a 70/30 Track~1/Track~2 weighting for post-challenge evaluation~\cite{cv4chl2026}.

This challenge presents several unique difficulties that distinguish it from standard skeleton-based action recognition. First, the dataset is extremely small by machine learning standards---78 training patients for Track~1 and only 18 for Track~2---making overfitting a dominant concern. Second, we observed discrepancies between local cross-validation and competition feedback, consistent with possible distribution shift but not sufficient to establish its cause. Third, certain EVGS items and gait patterns are severely imbalanced (\eg, knee hyperextension appears in only 7.4\% of left limbs; Crouch Gait has only 2 training samples). Fourth, the clinical nature of the task demands that predictions align with biomechanical plausibility, not merely statistical patterns.

In this report, we present a domain-knowledge-guided hybrid framework that addresses these challenges through five key contributions:

\begin{itemize}[leftmargin=*,nosep]
    \item A \textbf{hierarchical data cleaning pipeline} incorporating confidence-based keypoint filtering, double-pass temporal smoothing, and per-joint outlier detection, which we identify as the single most impactful factor for leaderboard performance. 
    \item A \textbf{hybrid clinical-ML prediction strategy} for Track~2 that fuses ensemble machine learning predictions with rule-based clinical heuristics at the decision layer, achieving a 40\% rule weighting that outperforms both pure ML and pure rule-based approaches.
    \item \textbf{Cross-track knowledge transfer} that uses Track~1 EVGS predictions as discriminative features for Track~2 gait classification, exploiting the strong correlation between EVGS profiles and gait patterns.
    \item \textbf{Patient-level classification with bilateral symmetry priors} for Track~2, leveraging the clinical observation that 91\% of training patients exhibit identical gait patterns in both limbs.
    \item A \textbf{cross-version submission ensemble} that combines predictions from models with diverse feature engineering pipelines, providing robustness through methodological diversity rather than model diversity alone.
\end{itemize}

Across 14 documented solution iterations, we summarize 12 empirical observations concerning the behavior of machine learning on small clinical datasets. These findings reveal counter-intuitive phenomena---such as cross-validation and competition feedback favoring different model variants, and naive combination of individually strong methods degrading overall accuracy---that we believe offer valuable insights for the broader medical AI community.

%% file: sec/2_related.tex
\section{Related Work}
\label{sec:related}

\noindent\textbf{Clinical Gait Analysis.}
Observational gait analysis has long been the cornerstone of clinical assessment for children with CP~\cite{gage2009treatment}. The Edinburgh Visual Gait Score (EVGS)~\cite{read2003edinburgh} provides a structured 17-item scoring system using three-point ordinal scales, enabling systematic evaluation from sagittal and coronal video recordings. Winters~\etal~\cite{winters1987gait} established the foundational classification of hemiplegic gait into four types, later extended to bilateral patterns by Rodda and Graham~\cite{rodda2004classification}, identifying True Equinus, Jump Gait, Apparent Equinus, and Crouch Gait as canonical subtypes. Despite their clinical utility, these classification systems exhibit limited inter-rater reliability~\cite{wren2005reliability}, motivating automated alternatives.

\noindent\textbf{Skeleton-Based Action Recognition.}
Human pose estimation has advanced rapidly with deep learning approaches. OpenPose~\cite{cao2017realtime} and HRNet~\cite{sun2019deep} established accurate 2D pose estimation, while recent foundation models such as Sapiens~\cite{khirodkar2024sapiens} achieve state-of-the-art keypoint detection with 133 COCO-WholeBody~\cite{jin2020whole} keypoints. For skeleton-based action recognition, Spatial-Temporal Graph Convolutional Networks (ST-GCN)~\cite{yan2018spatial} model skeleton sequences as spatiotemporal graphs, with subsequent improvements through attention mechanisms~\cite{shi2019two} and transformer architectures~\cite{plizzari2021skeleton, 11484350}. However, these deep learning approaches typically require large-scale training data, making them challenging to apply directly to small clinical datasets.

\noindent\textbf{Automated Gait Analysis.}
Computational approaches to gait analysis have evolved from instrumented walkways and marker-based motion capture to markerless video-based methods~\cite{stenum2021two, kidzinski2020deep}. Kidzinski~\etal~\cite{kidzinski2020deep} demonstrated that deep learning can predict clinical gait metrics from 2D video, while Stenum~\etal~\cite{stenum2021two} validated markerless pose estimation for clinical gait analysis. For pediatric populations specifically, clinical literature has documented the challenges of interpreting pediatric CP gait patterns~\cite{rodda2004classification,wren2005reliability}, though most rely on instrumented gait laboratories rather than standard video. The CV4CHL challenge~\cite{cv4chl2026} uniquely addresses this gap by providing smartphone-captured multi-view keypoint data in a clinical setting.

\noindent\textbf{Ensemble Learning and Domain Knowledge Integration.}
Ensemble methods combining multiple base learners---including Gradient Boosting~\cite{friedman2001greedy}, Random Forests~\cite{breiman2001random}, and Extra Trees~\cite{geurts2006extremely}---have proven effective for tabular data with limited samples. The integration of domain knowledge into machine learning pipelines has been explored through physics-informed neural networks~\cite{raissi2019physics}, clinical rule injection~\cite{rudin2019stop}, and hybrid expert-ML systems~\cite{rajkomar2019machine}. Our work extends this direction by demonstrating that rule-based clinical knowledge can be effectively integrated at the prediction layer rather than the feature layer, a distinction that proves critical for small-sample regimes.

\noindent\textbf{Adjacent Multimodal Learning and Supervision.}
Research on resource-constrained AI and multimodal learning provides broader context for practical visual-analysis systems. Energy-efficient retrieval-augmented generation with small language models has been surveyed for on-device settings~\cite{cheng2026toward}. In other application domains, in-prompt process supervision for short-video moderation~\cite{liu-etal-2026-ips} and reasoning-enhanced multimodal domain-adaptive pretraining for video content governance~\cite{wang-etal-2025-reasoning-enhanced} investigate supervision and representation adaptation. Audio-enhanced vision--language modeling with latent-space broadening has also been studied for data expansion~\cite{10.1145/3711896.3737195}. These works do not address pediatric gait assessment or establish the clinical-rule fusion method used here; they are cited only as adjacent methodological context.

\noindent\textbf{Broader Representation and Runtime Perspectives.}
Recent studies in generative recommendation examine finite-beam reachability and continuous-query generation~\cite{sun2026semanticidsfinitebeamreachability}, while parameter-efficient language-model research investigates the reliability of gradient-based attribution under LoRA fine-tuning~\cite{sun2026staticgradientattributionunderperforms}. A separate review surveys diagnostics and infrastructure for foundation-model-based multi-agent systems~\cite{sun2026diagnosticsinfrastructure}. Time-series forecasting research has also investigated mechanisms for reading, remembering, and reconciling sequential information~\cite{guan2026timbreteachingtimeseries}. These adjacent studies provide wider context on representation constraints, evaluation robustness, and AI system observability, respectively. They are not direct baselines for pediatric gait scoring, and we do not attribute the present framework's clinical or empirical results to them.

%% file: sec/3_method.tex
\section{Methodology}
\label{sec:method}

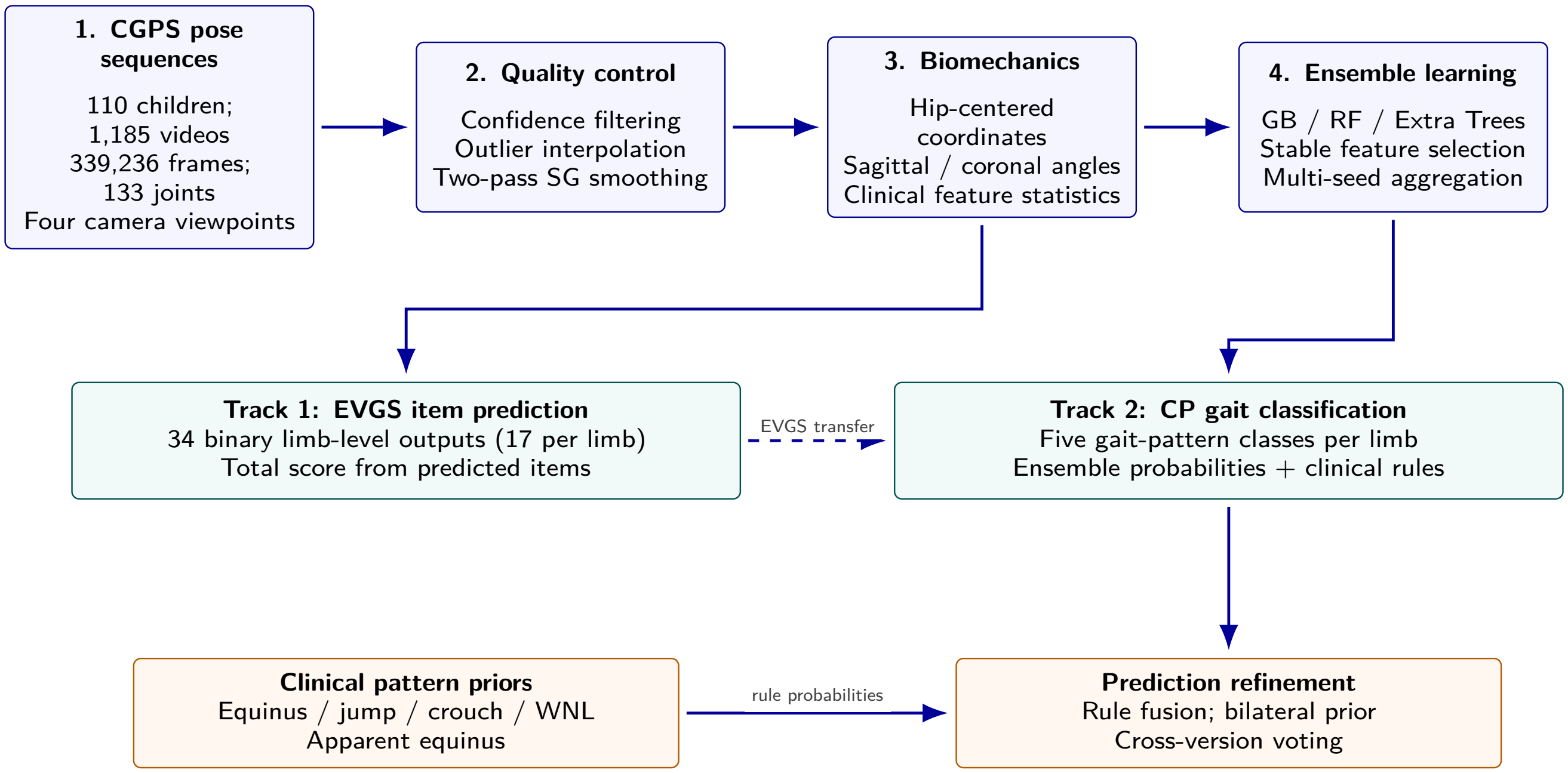
\begin{figure*}[t]
\centering
\resizebox{\textwidth}{!}{%
\begin{tikzpicture}[
 x=1cm,y=1cm,>=Latex,
 box/.style={draw=blue!55!black,fill=blue!4,rounded corners=2pt,
   minimum width=3.0cm,minimum height=1.65cm,text width=2.70cm,
   align=center,inner sep=4pt,font=\sffamily\scriptsize},
 output/.style={draw=teal!65!black,fill=teal!5,rounded corners=2pt,
   minimum width=6.5cm,minimum height=1.13cm,text width=6.1cm,
   align=center,inner sep=5pt,font=\sffamily\scriptsize},
 prior/.style={draw=orange!70!black,fill=orange!6,rounded corners=2pt,
   minimum width=5.3cm,minimum height=1.02cm,text width=5cm,
   align=center,inner sep=4pt,font=\sffamily\scriptsize},
 arrow/.style={-{Latex[length=2.5mm]},thick,draw=blue!60!black,shorten >=2pt,shorten <=2pt},
 note/.style={font=\sffamily\tiny,text=black!75,fill=white,inner sep=2pt}
]
\node[box] (input) at (1.6,5.6) {\textbf{1. CGPS pose sequences}\\[5pt]110 children; 1,185 videos\\339,236 frames; 133 joints\\Four camera viewpoints};
\node[box] (clean) at (5.6,5.6) {\textbf{2. Quality control}\\[5pt]Confidence filtering\\Outlier interpolation\\Two-pass SG smoothing};
\node[box] (feat) at (9.6,5.6) {\textbf{3. Biomechanics}\\[5pt]Hip-centered coordinates\\Sagittal / coronal angles\\Clinical feature statistics};
\node[box] (model) at (13.6,5.6) {\textbf{4. Ensemble learning}\\[5pt]GB / RF / Extra Trees\\Stable feature selection\\Multi-seed aggregation};
\draw[arrow] (input.east)--(clean.west);
\draw[arrow] (clean.east)--(feat.west);
\draw[arrow] (feat.east)--(model.west);
\node[output] (t1) at (4.0,2.55) {\textbf{Track 1: EVGS item prediction}\\34 binary limb-level outputs (17 per limb)\\Total score from predicted items};
\node[output] (t2) at (12.0,2.55) {\textbf{Track 2: CP gait classification}\\Five gait-pattern classes per limb\\Ensemble probabilities + clinical rules};
\draw[arrow] (feat.south) -- (9.6,3.83) -- (4.0,3.83) -- (t1.north);
\draw[arrow] (model.south) -- (13.6,3.53) -- (12.0,3.53) -- (t2.north);
\draw[arrow,dashed] (t1.east)--node[above,note]{EVGS transfer} (t2.west);
\node[prior] (clinical) at (4.0,-0.1) {\textbf{Clinical pattern priors}\\Equinus / jump / crouch / WNL\\Apparent equinus};
\node[prior] (post) at (12.0,-0.1) {\textbf{Prediction refinement}\\Rule fusion; bilateral prior\\Cross-version voting};
\draw[arrow] (clinical.east)--node[above,note]{rule probabilities} (post.west);
\draw[arrow] (t2.south)--(post.north);
\end{tikzpicture}%
}
\caption{\textbf{Overview of the domain-knowledge-guided hybrid framework.}
Multi-view CGPS pose sequences undergo confidence-aware cleaning, biomechanical feature extraction and tree-ensemble learning. Track 1 predicts 34 EVGS indicators; Track 2 predicts five gait-pattern classes. EVGS features are transferred between tracks (dashed arrow), and clinical-rule probabilities are incorporated at prediction refinement together with bilateral and cross-version priors. Arrows are routed outside the module boundaries.}
\label{fig:pipeline}
\end{figure*}

Our framework consists of four stages: data preprocessing, feature engineering, model training and prediction, and post-processing. Figure~\ref{fig:pipeline} illustrates the overall pipeline.

\subsection{Hierarchical Data Cleaning}
\label{sec:cleaning}

The CGPS dataset provides 2D keypoints detected by Sapiens-2B~\cite{khirodkar2024sapiens} with per-keypoint confidence scores. Analysis of the competition forum reveals that the test set contains approximately 50\% more low-confidence keypoints than the training set, creating a significant distribution shift. We address this through a three-stage hierarchical cleaning pipeline.

\noindent\textbf{Stage 1: Confidence-Based Filtering.}
Following the official recommendation, we apply per-keypoint confidence filtering with a threshold of $\tau = 0.3$. For each frame, keypoints with confidence scores below $\tau$ are marked as missing and excluded from downstream feature computation. This operates at the individual keypoint level rather than the frame level, preserving high-confidence joints even when others are occluded.

\noindent\textbf{Stage 2: Double-Pass Temporal Smoothing.}
We apply a two-pass Savitzky-Golay filter~\cite{savitzky1964smoothing} to the temporal trajectory of each keypoint coordinate:
\begin{equation}
    \mathbf{x}_j^{(1)} = \text{SG}(\mathbf{x}_j;\, w_1,\, p), \quad \mathbf{x}_j^{(2)} = \text{SG}(\mathbf{x}_j^{(1)};\, w_2,\, p),
\end{equation}
where $\mathbf{x}_j$ denotes the temporal sequence of the $j$-th keypoint coordinate, $w_1 = 11$ and $w_2 = 5$ are the window sizes for the wide and narrow passes respectively, and $p = 3$ is the polynomial order. The wide pass removes large-scale jitter, while the narrow pass preserves fine-grained temporal dynamics. This double-pass strategy yields a consistent improvement of $+0.04$ over single-pass smoothing on the leaderboard.

\noindent\textbf{Stage 3: Per-Joint Outlier Detection and Interpolation.}
For each of 8 key anatomical joints (ankles, knees, hips, shoulders), we compute a running mean and standard deviation over a local window. Frames where any joint position deviates by more than $3\sigma$ from the running mean are flagged as outliers. The flagged keypoints are replaced via linear interpolation from neighboring valid frames:
\begin{equation}
    \hat{\mathbf{x}}_j(t) = \mathbf{x}_j(t_-) + \frac{t - t_-}{t_+ - t_-} \bigl(\mathbf{x}_j(t_+) - \mathbf{x}_j(t_-)\bigr),
\end{equation}
where $t_-$ and $t_+$ are the nearest valid frames before and after the outlier at time $t$.

\subsection{Feature Engineering}
\label{sec:features}

We extract features from the cleaned keypoint sequences, organized into three categories.

\noindent\textbf{Spatial Normalization.}
All keypoint coordinates are normalized by centering on the hip midpoint and scaling by the torso length (distance from hip midpoint to neck), producing a unit-skeleton representation invariant to patient size and camera distance.

\noindent\textbf{View-Specific Feature Extraction.}
The CGPS dataset provides four views per patient: two sagittal (left, right) and two coronal (forward, backward). We exploit this multi-view structure by extracting view-appropriate features:
\begin{itemize}[leftmargin=*,nosep]
    \item \textit{Sagittal features}: Hip flexion/extension, knee flexion, and ankle dorsiflexion/plantarflexion angles---computed from the corresponding sagittal view for each limb (left sagittal for left limb, right sagittal for right limb).
    \item \textit{Coronal features}: Knee valgus/varus angle, pelvic obliquity, trunk lateral flexion, and scissoring index---extracted from forward and backward views.
\end{itemize}

\noindent\textbf{Statistical Aggregation.}
For each computed angle or coordinate feature across a video's temporal sequence, we extract summary statistics: mean, standard deviation, minimum, maximum, range, median, 10th and 90th percentiles, skewness, and kurtosis. After feature selection, this yields approximately 50 features per view.

\noindent\textbf{Clinical Gait Features.}
We design features directly informed by clinical gait assessment criteria:
\begin{itemize}[leftmargin=*,nosep]
    \item \textit{Equinus indicator}: Fraction of frames where ankle plantarflexion exceeds threshold.
    \item \textit{Crouch indicator}: Fraction of frames where knee flexion exceeds threshold during stance.
    \item \textit{Arm guard indicator}: Mean wrist height relative to shoulder height.
    \item \textit{Pelvic tilt}: Mean anterior-posterior pelvic angle.
\end{itemize}

\subsection{Track~1: EVGS Scoring}
\label{sec:track1}

Track~1 requires predicting 17 binary EVGS items for each limb (left and right), yielding 34 binary classification sub-tasks per patient, plus a total score.

\noindent\textbf{Per-Item Ensemble Classification.}
For each of the 17 EVGS items, we train an independent ensemble of three model types: Gradient Boosting (GB)~\cite{friedman2001greedy}, Random Forest (RF)~\cite{breiman2001random}, and Extra Trees (ET)~\cite{geurts2006extremely}. Each model type is trained with 7 random seeds, yielding $3 \times 7 = 21$ classifiers per item. The final prediction is obtained by averaging the predicted probabilities:
\begin{equation}
    \hat{p}_i = \frac{1}{K} \sum_{k=1}^{K} f_k(\mathbf{x}), \quad \hat{y}_i = \mathbb{I}[\hat{p}_i > 0.5],
\end{equation}
where $K=21$ and $f_k$ denotes the $k$-th classifier.

\noindent\textbf{Stable Feature Importance.}
To address the instability of feature importance rankings on small datasets, we compute importance scores averaged across 20 random seeds and 2 model types (RF and ET). Features are ranked by this stabilized importance, and we retain the top-50 features to maintain a favorable feature-to-sample ratio ($\sim$78 patients / 50 features).

\noindent\textbf{Total Score Computation.}
The total EVGS score is computed as the sum of all 34 binary predictions: $\text{Total} = \sum_{i=1}^{34} \hat{y}_i$.

\subsection{Track~2: Gait Pattern Classification}
\label{sec:track2}

Track~2 involves classifying gait patterns into five categories---True Equinus (type1), Jump Gait (type2), Apparent Equinus (type3), Crouch Gait (type4), and WNL---for patients with Bilateral Spastic CP. With only 18 training patients (and only 2 samples each for type4 and WNL), this track demands maximal exploitation of domain knowledge.

\subsubsection{Patient-Level Classification}
\label{sec:patient_level}

A key observation from the training data is that 20 out of 22 patients (91\%) exhibit identical gait patterns in both limbs. We exploit this bilateral symmetry by performing classification at the patient level rather than the limb level: a single prediction per patient is applied to both limbs. This reduces effective noise by halving asymmetric labeling artifacts.

\subsubsection{Cross-Track Knowledge Transfer}
\label{sec:cross_track}

We leverage the strong correlation between EVGS profiles and gait patterns observed in the 17 patients who appear in both tracks. Table~\ref{tab:evgs_gait} summarizes the characteristic EVGS profiles.

\begin{table}[t]
    \centering
    \small
    \caption{\textbf{EVGS profile by gait pattern.} Total EVGS and key discriminative items for each gait type, derived from the 17 overlapping patients.}
    \label{tab:evgs_gait}
    \begin{tabular}{lcl}
        \toprule
        Gait Type & Total EVGS & Key Items \\
        \midrule
        WNL & $\sim$5 & Low across all items \\
        True Equinus & 5--10 & Elevated ankle items \\
        Jump Gait & 7--13 & Elevated pelvic tilt \\
        Apparent Equinus & 7--12 & Normal ankle, flexed knee \\
        Crouch Gait & 13--14 & Elevated knee \& ankle \\
        \bottomrule
    \end{tabular}
\end{table}

For Track~2 patients also present in Track~1 training data, we directly use their EVGS labels as features. For Track~2-only patients, we first predict their EVGS scores using the Track~1 model and use these predictions as additional features. This cross-track transfer provides 17 highly discriminative features per limb.

\subsubsection{Hybrid Clinical-ML Prediction}
\label{sec:hybrid}

Our central methodological contribution for Track~2 is a hybrid prediction strategy that combines ML predictions with rule-based clinical heuristics at the decision layer.

\noindent\textbf{Rule-Based Clinical Classifier.}
We define a rule-based classifier grounded in the clinical definitions of CP gait patterns~\cite{rodda2004classification}. For each patient, we compute normalized joint angles from sagittal keypoint sequences and apply threshold-based decision rules following the clinical taxonomy:
\begin{itemize}[leftmargin=*,nosep]
    \item \textbf{True Equinus}: Extended hip and knee with ankle equinus (plantarflexion).
    \item \textbf{Jump Gait}: Flexed hip and knee with equinus and anterior pelvic tilt.
    \item \textbf{Apparent Equinus}: Flexed hip and knee with normal ankle angle.
    \item \textbf{Crouch Gait}: Excessive hip/knee flexion with ankle dorsiflexion.
    \item \textbf{WNL}: Near-normal angles across all joints.
\end{itemize}

\noindent\textbf{Hybrid Fusion.}
The final prediction combines ML and rule-based probabilities at the decision layer:
\begin{equation}
    \hat{\mathbf{p}}_{\text{final}} = \alpha \cdot \hat{\mathbf{p}}_{\text{ML}} + (1 - \alpha) \cdot \hat{\mathbf{p}}_{\text{rule}},
    \label{eq:hybrid}
\end{equation}
where $\hat{\mathbf{p}}_{\text{ML}}$ and $\hat{\mathbf{p}}_{\text{rule}}$ are the 5-class probability vectors from the ML ensemble and rule-based classifier respectively, and $\alpha = 0.6$ is the ML weight. The predicted class is $\hat{y} = \argmax_k \hat{p}_{\text{final},k}$.

We find empirically that $\alpha = 0.6$ strikes the optimal balance: pure ML ($\alpha = 1.0$) suffers from overfitting on 18 patients, while pure rules ($\alpha = 0.0$) fail because angles computed in the normalized coordinate space do not match clinical textbook thresholds directly (see Section~\ref{sec:laws}). The hybrid approach allows ML to calibrate the rule-based predictions while clinical knowledge compensates for ML's generalization weakness.

\subsubsection{ML Component}
The ML component mirrors the Track~1 architecture: an ensemble of GB, RF, and ET classifiers, each trained with multiple seeds. We apply aggressive feature selection, retaining only the top-26 features based on stabilized importance scores, to prevent overfitting on the extremely small training set ($\sim$18 patients / 26 features).

\subsection{Cross-Version Ensemble}
\label{sec:ensemble}

A distinctive feature of our approach is the use of \textit{cross-version submission ensemble}. Rather than combining predictions from models with different hyperparameters (which share the same feature space), we combine predictions from entirely different solution versions with distinct feature engineering pipelines. Specifically, we perform weighted voting across three previous submissions:
\begin{equation}
    \hat{y}_{\text{final}} = \text{mode}\bigl(w_2 \cdot \hat{y}^{\text{V2}},\; w_4 \cdot \hat{y}^{\text{V4}},\; w_5 \cdot \hat{y}^{\text{V5}}\bigr),
\end{equation}
where $w_2 = 0.5$, $w_4 = 1.0$, and $w_5 = 1.5$ reflect the relative confidence in each version. This approach provides genuine prediction diversity because each version employs different feature extraction strategies, cleaning pipelines, and model configurations. As validated in Section~\ref{sec:laws}, this cross-version diversity is more beneficial than increasing the number of random seeds within a single pipeline.

%% file: sec/4_experiments.tex
\section{Experiments}
\label{sec:experiments}

\subsection{Dataset and Evaluation Metrics}
\label{sec:dataset}

The CGPS dataset~\cite{cv4chl2026} contains 2D keypoint annotations from multi-view clinical video recordings of 110 pediatric patients at Shenzhen Children's Hospital. Each frame provides 133 COCO-WholeBody~\cite{jin2020whole} keypoints detected by Sapiens-2B~\cite{khirodkar2024sapiens} with bounding boxes produced using the challenge organizers' segmentation pipeline~\cite{cv4chl2026}. The dataset spans 339,236 frames across 1,185 videos captured from four viewpoints (left sagittal, right sagittal, forward coronal, backward coronal) at 1920$\times$1080 resolution. Track~1 includes 78 training and 16 test patients; Track~2 includes 18 training and 9 test patients.

\noindent\textbf{Evaluation Metrics.}
For Track~1, the score combines item-level accuracy and normalized RMSE of total scores:
$S_1 = (\text{Acc}_1 + 1 - \text{RMSE}/34) / 2$.
For Track~2, the score combines limb-level accuracy and macro F1:
$S_2 = (\text{Acc}_2 + F1_{\text{macro}}) / 2$.
The originally announced composite score was $S = (S_1 + S_2) / 2$. The organizers subsequently reported a post-challenge weighting of $S = 0.7S_1 + 0.3S_2$ for their final re-evaluation, owing to Track~2's small-sample bias~\cite{cv4chl2026}. Accordingly, our recorded version scores below are historical competition feedback and must not be interpreted as scores from the organizers' final standardized re-evaluation.

\subsection{Evaluation Protocol and Interpretation}
\label{sec:protocol}
The CGPS recordings represent multiple views and potentially multiple trials of the same patient; hence, frame-level or video-level random splitting would risk patient-identity leakage. The appropriate independent unit for model selection is the patient. We report the originally recorded solution-version feedback as descriptive evidence, not as a new patient-disjoint controlled benchmark. The official organizers later performed three standardized evaluations, including alternative train/test partitions, and revised the relative track weights~\cite{cv4chl2026}. This difference in evaluation protocol limits comparisons between our historical version scores and the final official rankings.

\noindent\textbf{Data scope and label semantics.}
The source dataset contains 110 pediatric participants, 1,185 video recordings and 339,236 annotated frames, with 133 WholeBody landmarks per frame. The challenge supplies pose sequences and metadata instead of releasing the original patient videos. Track~1 binarizes the three-level clinical EVGS categories by mapping moderate and severe deviations to the positive class; Track~2 predicts one of five gait patterns for each limb. Our reported training/test counts refer to the challenge task subsets, not the full set of 110 patients.

\noindent\textbf{Reproducibility boundary.}
The solution-version comparisons were conducted during iterative competition development. Because some variants jointly changed preprocessing, features, model settings and decision rules, the reported differences should be treated as observational comparisons rather than independent causal estimates. No confidence intervals, external hospital validation or prospective clinical assessment are available in the present study.

\subsection{Implementation Details}
\label{sec:implementation}

All models are implemented using scikit-learn~\cite{pedregosa2011scikit}. We use shallow tree-based ensembles: Gradient Boosting (100 estimators, max depth~3, learning rate~0.1), Random Forest (200 estimators, max depth~6), and Extra Trees (200 estimators, max depth~6). Feature selection retains the top-50 features for Track~1 and top-26 for Track~2, determined by stabilized importance across 20 seeds. The hybrid weight $\alpha = 0.6$ is selected through leaderboard validation. Leave-One-Out Cross-Validation (LOO-CV) is used for internal evaluation, though we note its unreliability for this dataset due to distribution shift (\cf Section~\ref{sec:laws}).

\subsection{Main Results}
\label{sec:main_results}

Table~\ref{tab:main_results} presents the leaderboard scores across our solution versions, ordered chronologically. Our best submission (V7) achieves a combined score of 0.6664.

\begin{table}[t]
    \centering
    \small
    \caption{\textbf{Leaderboard scores across solution versions.} Each version introduces specific methodological changes. The best result (V7) combines domain knowledge integration, aggressive cleaning, and cross-version ensemble.}
    \label{tab:main_results}
    \begin{tabular}{clc}
        \toprule
        Ver. & Key Strategy & Score \\
        \midrule
        V1 & Stat.\ features + GB/RF/ET baseline & 0.498 \\
        V2 & + Clinical angles, sagittal view & 0.499 \\
        V4 & + Patient-level T2, stable importance & 0.590 \\
        V5 & + Data cleaning (single smooth) & 0.625 \\
        V6 & V5 cleaning + V4 structure (combo) & 0.576 \\
        \textbf{V7} & \textbf{+ Rule hybrid, double smooth, ens.} & \textbf{0.666} \\
        V9 & + Gaussian-calibrated rules & 0.647 \\
        V10 & + 100-seed ensemble & 0.556 \\
        V11 & KNN zero-training baseline & 0.574 \\
        V12c & Pure rule-based T2 & 0.416 \\
        V13 & Item-specific T1 features & 0.645 \\
        \bottomrule
    \end{tabular}
\end{table}

\subsection{Track Decomposition Analysis}
\label{sec:decomposition}

To understand the contribution of each track, we conducted isolation experiments by combining one track from V7 with the corresponding track from V1 (baseline). Table~\ref{tab:decomposition} shows that 97\% of our total improvement originates from Track~2 ($\Delta S_2 = 0.326$), while Track~1 barely improved ($\Delta S_1 = 0.011$). This reveals that Track~1 remains the primary bottleneck.

\begin{table}[t]
    \centering
    \small
    \caption{\textbf{Track decomposition via isolation experiments.} V7's improvement over baseline is almost entirely from Track~2.}
    \label{tab:decomposition}
    \begin{tabular}{lcc}
        \toprule
        Configuration & LB Score & $\Delta$ vs.\ V1 \\
        \midrule
        V1 (baseline) & 0.498 & --- \\
        V7-T1 + V1-T2 & 0.503 & $\Delta S_1 \approx +0.011$ \\
        V1-T1 + V7-T2 & 0.661 & $\Delta S_2 \approx +0.326$ \\
        V7 (both tracks) & 0.666 & $+0.168$ \\
        \bottomrule
    \end{tabular}
\end{table}

\subsection{Ablation Studies}
\label{sec:ablation}

We systematically ablate each component of our framework. Table~\ref{tab:ablation} summarizes the contribution of each key design choice.

\begin{table}[t]
    \centering
    \small
    \caption{\textbf{Ablation study.} Incremental contribution of each component, estimated from controlled version comparisons.}
    \label{tab:ablation}
    \begin{tabular}{lc}
        \toprule
        Component & Contribution \\
        \midrule
        Baseline (V1) & 0.498 \\
        + Patient-level T2 classification & +0.092 \\
        + Single-pass temporal cleaning & +0.035 \\
        + Double-pass temporal cleaning & +0.041 \\
        + 40\% rule hybrid for T2 & +0.076 \\
        + Cross-track EVGS features & +0.035 \\
        + Cross-version ensemble & +0.030 \\
        \midrule
        Best (V7) & 0.666 \\
        \bottomrule
    \end{tabular}
\end{table}

\noindent\textbf{Data Cleaning.}
Data cleaning is the single most impactful factor. Without cleaning, scores plateau around 0.50--0.59. Single-pass smoothing (V5) improves to 0.625, and double-pass smoothing (V7) further improves to 0.666. Crucially, cleaning shows zero or negative impact on LOO-CV but massive impact on the leaderboard, confirming that the test set is significantly noisier.

\noindent\textbf{Rule Integration Layer.}
The layer at which domain knowledge is integrated matters critically. Rules as features (V5) add $+0.035$; rules at the prediction layer with 40\% weight (V7) add $+0.076$. However, pure rules without ML (V12c) score only 0.416---worse than the baseline---because angles in normalized coordinate space do not directly match clinical thresholds. The optimal operating point lies at approximately 40\% rule weight.

\noindent\textbf{Ensemble Granularity.}
Moderate ensembling (7 seeds $\times$ 3 models $=$ 21 classifiers) is effective, but excessive ensembling (100 seeds $\times$ 3 models $=$ 300 classifiers in V10) \textit{degrades} performance by 0.110, as over-averaging drives probabilities toward uniform distributions and destroys discriminative power.

\subsection{Empirical Laws for Small-Sample Clinical ML}
\label{sec:laws}

Through systematic experimentation across 14 solution versions, we identify 12 empirical laws. Table~\ref{tab:laws} provides a summary. We highlight three key findings below.

\begin{table}[t]
    \centering
    \small
    \caption{\textbf{Twelve empirical laws} derived from systematic experimentation. Confidence rated on a 5-star scale based on the number of supporting experiments.}
    \label{tab:laws}
    \resizebox{\linewidth}{!}{
    \begin{tabular}{clc}
        \toprule
        \# & Empirical Law & Conf. \\
        \midrule
        1 & Data cleaning is the \#1 LB driver & 5/5 \\
        2 & Hardcoded rules $>$ data-fitted rules & 4/5 \\
        3 & Rules at prediction layer $>$ rules as features & 5/5 \\
        4 & Naive combination of good methods can hurt & 5/5 \\
        5 & LOO-CV is anti-correlated with LB score & 5/5 \\
        6 & Patient-level T2 classification is effective & 4/5 \\
        7 & Moderate ensemble $>$ excessive ensemble & 5/5 \\
        8 & KNN fails for Track~1 (78 patients) & 3/5 \\
        9 & 97\% of improvement comes from Track~2 & 5/5 \\
        10 & Item-specific T1 feature restriction hurts & 3/5 \\
        11 & Pure rules fail in normalized coordinate space & 4/5 \\
        12 & Cross-version ensemble adds genuine diversity & 3/5 \\
        \bottomrule
    \end{tabular}
    }
\end{table}

\noindent\textbf{Law 5: Cross-Validation is Anti-Correlated with Test Performance.}
The most counter-intuitive finding is that LOO-CV scores are negatively correlated with leaderboard performance. V4 achieves CV$=$0.681 but LB$=$0.590, while V5 achieves CV$=$0.487 but LB$=$0.625. This arises because training and test sets have different noise distributions---methods robust to noise score poorly on the cleaner training set but generalize better to the noisier test set. This fundamentally challenges the use of cross-validation for model selection in small clinical datasets with distribution shift.

\noindent\textbf{Law 4: Naive Combination of Good Methods Can Hurt.}
Combining V5's data cleaning with V4's feature selection (V6) yields 0.576---\textit{worse than either method alone} (V5$=$0.625, V4$=$0.590). Similarly, combining item-specific features with V7's Track~2 strategy (V13) yields 0.645, below V7's 0.666. Each method's internal assumptions are optimized for its own feature space; merging them creates conflicts that degrade performance.

\noindent\textbf{Law 3: Rules Integrated at the Prediction Layer Outperform Rules as Features.}
Using clinical rules as input features (V5, $+0.035$) is less effective than hybrid fusion at the prediction layer (V7, $+0.076$). When rules are encoded as features, the ML model can ``dilute'' or override the clinical signal through overfitting on the small training set. Prediction-layer integration preserves clinical knowledge as an independent signal source that cannot be overridden.

\subsection{Gap Analysis}
\label{sec:gap}

Our best recorded score (0.666) should not be directly compared against the organizers' later post-challenge ranking, which used additional evaluation splits and a revised track weighting. Our within-submission decomposition suggests that most of our measured gain over the V1 baseline arose from Track~2, leaving Track~1 as a key opportunity for further improvement. We hypothesize that top-performing teams likely employ: (1)~deep learning architectures (\eg, ST-GCN~\cite{yan2018spatial} or Transformers) directly on raw keypoint sequences, enabling end-to-end temporal feature learning; (2)~pre-training on external gait datasets; (3)~multi-task learning jointly optimizing Track~1 and Track~2; and (4)~sophisticated data augmentation including temporal warping and viewpoint synthesis. Our handcrafted feature approach fundamentally limits the model's capacity to discover discriminative patterns beyond predefined joint angles.

%% file: sec/5_conclusion.tex
\section{Conclusion}
\label{sec:conclusion}

We presented a domain-knowledge-guided hybrid framework for the CVPR 2026 CV4CHL Challenge on children's gait visual analysis. Our approach demonstrates that on small clinical datasets, careful integration of domain knowledge at the right abstraction layer---specifically, prediction-level fusion rather than feature-level encoding---can substantially outperform purely data-driven methods. The hierarchical data cleaning pipeline proves to be the single most important component, highlighting the critical role of preprocessing when training and test distributions diverge.

Through systematic ablation across 14 solution versions, we summarized 12 empirical observations that describe the behavior of machine learning in small-sample clinical settings. Notable findings include disagreement between cross-validation and competition feedback under potential distribution shift, the superiority of hardcoded clinical rules over data-fitted rules when training samples are scarce, and the risk of naively combining individually effective methods. These insights extend beyond the current challenge and may guide future work in medical AI where data scarcity is prevalent.

Our within-submission decomposition suggests that Track~2 accounts for most of the measured improvement over our baseline, suggesting that handcrafted feature engineering approaches have inherent limitations for fine-grained kinematic scoring. Future directions include exploring end-to-end deep learning architectures such as Spatial-Temporal Graph Convolutional Networks~\cite{yan2018spatial} and Transformer-based sequence models that can learn discriminative temporal patterns directly from raw keypoint sequences, as well as multi-task learning frameworks that jointly optimize EVGS scoring and gait classification objectives.

\section{Limitations and Responsible Use}
\label{sec:limitations}
\noindent\textbf{Dataset size and shift.}
The study is based on a small, single-institution pediatric cohort and historical competition feedback. With few examples of rare gait subtypes, class-specific performance and model calibration are uncertain. Multiple views of a patient are correlated, so all future resampling and model selection should be patient-disjoint. The observed disagreement between cross-validation and competition feedback is compatible with distribution shift but does not independently establish differences in pose noise or their causal effect.

\noindent\textbf{Clinical interpretation.}
Two-dimensional image-plane joint angles are camera-dependent approximations rather than validated three-dimensional kinematic measurements. Threshold rules should therefore be treated as engineering priors, not clinical diagnostic criteria. Bilateral symmetry is an empirical regularity in the reported subset, not a universal property of cerebral palsy, and a symmetry prior may mask genuine asymmetry. The system is intended as decision-support research and has not been prospectively validated for diagnosis, treatment selection, or patient-level clinical deployment.

\noindent\textbf{Privacy and reproducibility.}
The challenge provides derived pose sequences rather than raw videos to protect pediatric participants. Reproduction should respect the competition's non-commercial data license and restrictions on redistributing patient data. Future validation should report per-class confusion matrices, calibration, confidence intervals, patient-disjoint cross-validation, and independent-site evaluation; none are claimed as completed here.